\documentclass[11pt]{article}

\usepackage[preprint]{acl}

\usepackage{times}
\usepackage{latexsym}
\usepackage[T1]{fontenc}
\usepackage[utf8]{inputenc}
\usepackage{microtype}
\usepackage{inconsolata}

\usepackage{amsmath,amssymb}
\usepackage{graphicx}
\usepackage{booktabs}
\usepackage{colortbl} 
\usepackage{multirow}
\usepackage{paralist}
\usepackage[capitalize,noabbrev]{cleveref}
\crefname{equation}{Eq.}{Eqs.}
\Crefname{equation}{Eq.}{Eqs.}
\creflabelformat{equation}{#2#1#3}

\crefname{section}{\S}{\S\S}
\Crefname{section}{\S}{\S\S}
\crefname{subsection}{\S}{\S\S}
\Crefname{subsection}{\S}{\S\S}
\crefname{subsubsection}{\S}{\S\S}
\Crefname{subsubsection}{\S}{\S\S}

\newsavebox{\fullwidthtablebox}

\NewDocumentEnvironment{fullwidthtabular}{m m +b}{%
    \sbox{\fullwidthtablebox}{%
        \begin{tabular}{#2}
            #3
        \end{tabular}%
    }%
    \setlength{\tabcolsep}{%
        \dimexpr\tabcolsep+
        (\textwidth-\wd\fullwidthtablebox)/#1\relax
    }%
    \begin{tabular}{#2}
        #3
    \end{tabular}%
}{}

\newsavebox{\columnwidthtablebox}
\NewDocumentEnvironment{columnwidthtabular}{m m +b}{%
    \sbox{\columnwidthtablebox}{\begin{tabular}{#2}#3\end{tabular}}%
    \setlength{\tabcolsep}{%
        \dimexpr\tabcolsep+(\columnwidth-\wd\columnwidthtablebox)/#1\relax
    }%
    \begin{tabular}{#2}#3\end{tabular}%
}{}

\title{Latent-R1: Learning Efficient Hybrid Reasoning with Discrete Latent Codes}

\author{
Minghan Wang\textsuperscript{1}, Hao Yang\textsuperscript{1}, Ye Bai\textsuperscript{2}\\ \textbf{Thuy-Trang Vu}\textsuperscript{1}, \textbf{Ehsan Shareghi}\textsuperscript{3}, \textbf{Gholamreza Haffari}\textsuperscript{1} \\
\textsuperscript{1}Department of Data Science \& AI, Monash University \\ 
\textsuperscript{2}Faculty of Medicine Dentistry and Health Sciences, University of Melbourne \\
\textsuperscript{3}Department of Computer Science, University College London \\
\texttt{\{minghan.wang, hao.yang, trang.vu1,gholamreza.haffari\}@monash.edu} \\
\texttt{ye.bai2@student.unimelb.edu.au} \\
\texttt{ehsan.shareghi@ucl.ac.uk} \\
}

\begin{document}
\maketitle

\begin{abstract}
Chain-of-thought reasoning improves the problem-solving capabilities of large language models (LLMs) at the expense of substantial generation cost. 
Latent reasoning offers a promising approach to reducing this cost, yet existing methods often require specialized computational mechanisms or restrict the flexibility of reasoning representations.
We propose \textbf{Latent-R1}, which enables LLMs to freely alternate between textual and discrete latent reasoning within standard autoregressive generation. 
Through a two-stage training approach, it learns compact reasoning representations and optimizes their use to balance answer correctness and generation cost.
Experiments across three model scales show consistent improvements in reasoning cost-effectiveness over text-only reasoning on multiple benchmarks. 
Further analysis reveals distinct functional associations within the learned vocabulary and the emergence of efficient hybrid reasoning strategies. 
Latent-R1 translates these advantages into substantial reductions in inference latency and computational cost without requiring modifications to existing inference frameworks.
\end{abstract}
\section{Introduction}
\label{sec:introduction}

\begin{figure}[t]
    \centering
    \includegraphics[width=\columnwidth]{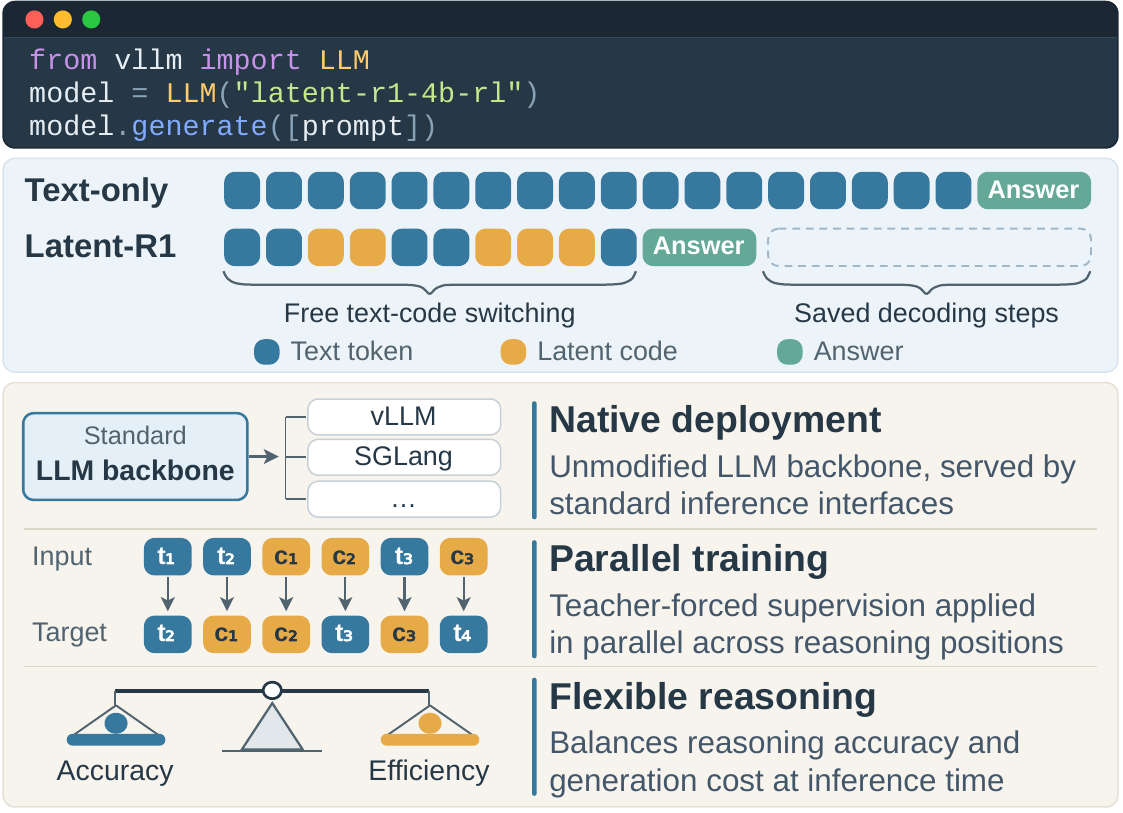}
    \caption{Latent-R1 combines textual and discrete latent reasoning within standard autoregressive generation, enabling flexible reasoning trajectories, parallel teacher-forced supervision, and compatibility with existing inference frameworks.}
    \vspace{-1em}
    \label{fig:overall}
\end{figure}


Chain-of-thought (CoT) reasoning substantially improves the problem-solving capabilities of large language models (LLMs)~\citep{wei2022cot}, but incurs considerable computational cost during inference. Many tokens in textual reasoning traces serve linguistic coherence rather than convey essential reasoning information~\citep{hao2024coconut,su2025tokenassorted,le2026redundancy}, motivating latent reasoning approaches that represent intermediate reasoning in a more compact form.


Continuous latent reasoning demonstrates the feasibility of efficient reasoning directly in the hidden representation space of LLMs, but often comes at the expense of reasoning accuracy, training parallelism, or compatibility with existing inference frameworks~\citep{hao2024coconut,shen2025codi,zhang2025softthinking,tan2025colar}. Discrete latent reasoning addresses the deployment challenge by representing latent computation as vocabulary tokens. Existing approaches, however, primarily explore predefined reasoning structures, such as compressed prefixes~\citep{su2025tokenassorted}, reasoning exclusively with abstract tokens~\citep{ramji2026abstractcot}, or discrete tokens with designated functional roles~\citep{lee2026cirf}. Hybrid reasoning approaches introduce greater flexibility in representation selection, but largely focus on combining textual and continuous representations through specialized generation mechanisms~\citep{yue2025hrpo,zhao2026hyrea,zhang2026tarpo,shen2025hybridcot}. These developments raise a research question: \textit{How can LLMs jointly learn discrete reasoning representations and flexible hybrid reasoning strategies to achieve a better accuracy-efficiency trade-off within standard autoregressive generation?}

\begin{figure*}[t]
    \centering
    \includegraphics[width=\textwidth]{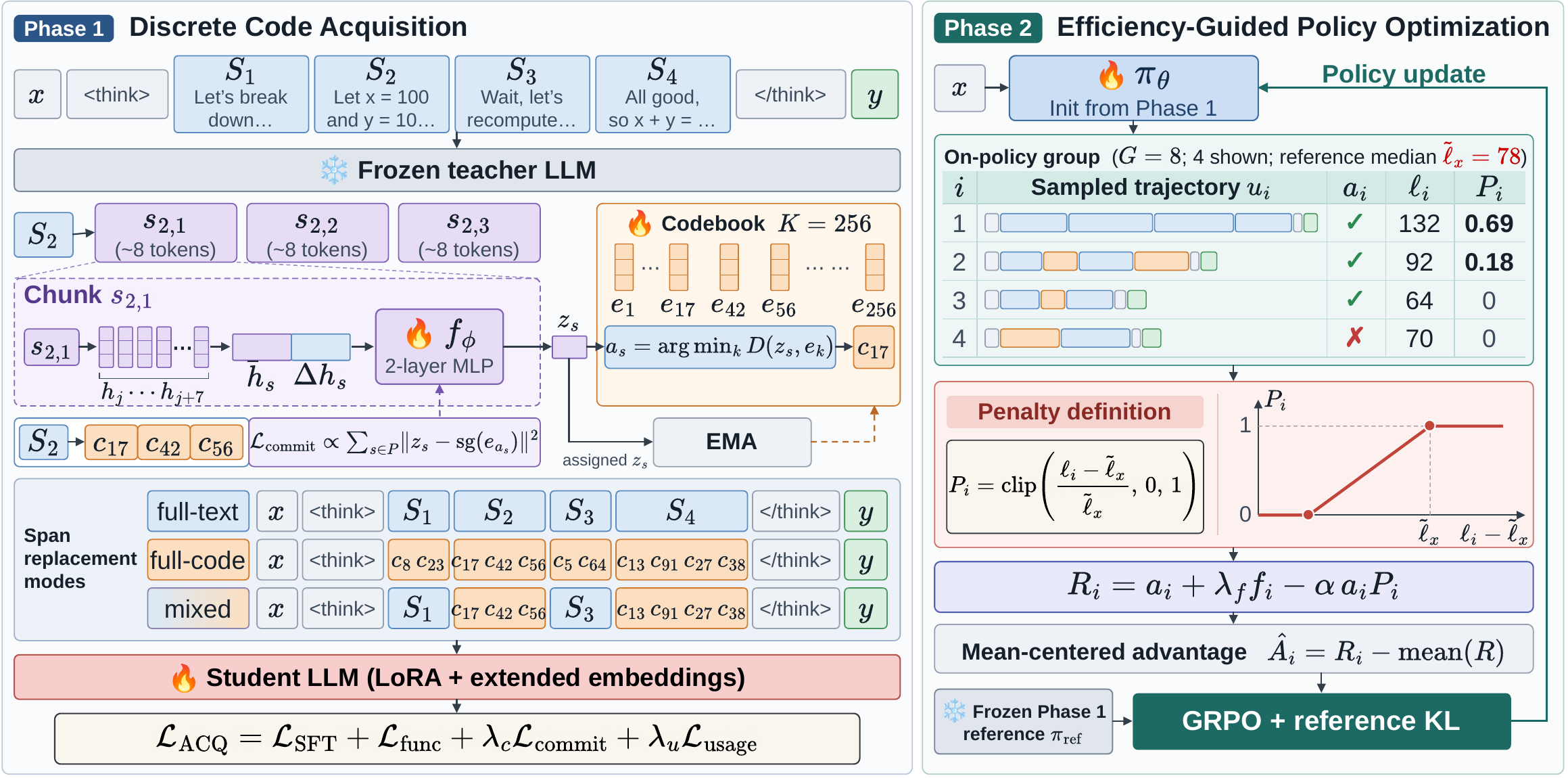}
    \caption{Overview of Latent-R1. The first stage learns discrete latent codes and integrates them into textual reasoning through joint training and functional alignment. The second stage optimizes hybrid reasoning trajectories using efficiency-guided reinforcement learning.}
    \vspace{-1em}
    \label{fig:method_overview}
\end{figure*}

To this end, we propose \textbf{Latent-R1}, a framework for learning efficient hybrid reasoning with discrete latent codes (\Cref{fig:overall}). Latent-R1 extends the vocabulary of a pretrained LLM with learnable reasoning tokens, allowing textual and latent representations to be freely interleaved within a single autoregressive sequence. We introduce a two-stage training approach that first acquires functional discrete representations from hidden-state transitions and then optimizes their use through efficiency-guided reinforcement learning (RL).


Experiments across three Qwen3 model scales~\citep{yang2025qwen3} demonstrate consistent improvements in reasoning cost-effectiveness (RCE; \Cref{sec:benchmark_evaluation}) over matched text-only models across mathematical, scientific, and knowledge-based reasoning benchmarks. Our analysis reveals emergent functional specialization within the learned vocabulary and a redistribution of reasoning computation between representations through RL. Inference experiments using vLLM~\citep{kwon2023vllm} further demonstrate substantial reductions in actual inference time. Our main contributions are:
\begin{compactitem}
    \item We propose Latent-R1, which jointly learns discrete reasoning representations from a pretrained LLM and hybrid reasoning strategies using standard parallel teacher-forced training.
    \item We introduce efficiency-guided RL that enables adaptive allocation of textual and latent reasoning to balance accuracy and efficiency without explicit rewards for code usage.
    \item We demonstrate practical inference gains through direct deployment in existing inference frameworks without modifying the backbone architecture or decoding algorithm.
\end{compactitem}
\section{Latent-R1}
\label{sec:method}

In Latent-R1, textual and latent reasoning are performed within a single autoregressive sequence. To enable this, we extend the original text vocabulary $\mathcal{V}_{\mathrm{text}}$ with $K$ latent tokens $\mathcal{V}_{\mathrm{code}}=\{c_1,\ldots,c_K\}$ and two boundary tokens $\mathcal{V}_{\mathrm{boundary}}=\{\texttt{<rcode>},\texttt{</rcode>}\}$, forming a joint vocabulary $\mathcal{V}=\mathcal{V}_{\mathrm{text}}\cup\mathcal{V}_{\mathrm{code}}\cup\mathcal{V}_{\mathrm{boundary}}$. All tokens are processed by the same LLM backbone and LM head. By generating boundary tokens, the model can switch between textual and latent reasoning at any point in the reasoning trajectory. Since each latent code requires only one decoding step, a sequence of codes can represent intermediate reasoning more compactly than its textual counterpart. An illustrative hybrid reasoning trace is provided in Appendix~\ref{app:hybrid_example}.

Latent-R1 is trained in two stages (\Cref{fig:method_overview}). For representation learning, Token Assorted~\citep{su2025tokenassorted} relies on a separately trained quantizer, while Abstract-CoT~\citep{ramji2026abstractcot} relies on iterative training and trajectory generation. In our first stage, \textit{Discrete Code Acquisition} (ACQ), we instead leverage pretrained LLM representations to jointly learn discrete codes and hybrid reasoning capabilities. Joint optimization adapts the codes to the requirements of subsequent reasoning, while deriving code targets from existing reasoning traces retains the parallelism of standard teacher-forced training (See more discussion on the design rational in Appendix~\ref{app:acq_design_rationale}). Building on the acquired capabilities, \textit{Efficiency-Guided Policy Optimization} uses RL to optimize the allocation of textual and latent reasoning to balance answer correctness and generation cost.

\subsection{Discrete Code Acquisition}
\label{sec:code_acquisition}
\paragraph{Transition-Based Code Learning}

To construct compact reasoning representations while allowing the model to switch between representations at meaningful boundaries, we organize each reasoning trace at two levels. We first divide the trace into natural reasoning spans $\mathcal{S}=(S_1,\ldots,S_n)$, which serve as the units of replacement in hybrid reasoning. Each span $S_i$ is further partitioned into non-overlapping chunks $(s_{i,1},\ldots,s_{i,q_i})$ with a target length of $m$ tokens, providing a relatively consistent granularity for quantization. Detailed segmentation rules are provided in Appendix~\ref{app:span_segmentation}.

Rather than encoding chunks directly from their surface text, we derive their representations from the contextual hidden states of a pretrained LLM. We initialize the student LLM from the same pretrained checkpoint as the frozen teacher, which processes the complete textual reasoning trace under causal attention. Let $\mathbf{h}_j\in\mathbb{R}^d$ denote the hidden state at token position $j$ from a selected intermediate layer. For each chunk $s$, we extract two complementary features:
\begin{equation}
\begin{aligned}
    \bar{\mathbf{h}}_s
    &= \frac{1}{|s|}\sum_{j\in s}\mathbf{h}_j,\\
    \Delta\mathbf{h}_s
    &= \mathbf{h}_{\mathrm{end}(s)}
       -\bar{\mathbf{h}}_s.
\end{aligned}
\label{eq:transition_features}
\end{equation}

The mean hidden state summarizes the contextual representations within the chunk, while the terminal residual captures how its final state differs from this aggregate. A transition encoder $f_\phi:\mathbb{R}^{2d}\rightarrow\mathbb{R}^d$ combines these features into a single representation:
\begin{equation}
    \mathbf{z}_s =
    f_\phi\left(
        [\bar{\mathbf{h}}_s;\Delta\mathbf{h}_s]
    \right).
    \label{eq:transition_encoding}
\end{equation}

We initialize the encoder through feature reconstruction (\Cref{eq:encoder_warmup}) and construct a codebook $\mathcal{C}=\{\mathbf{e}_1,\ldots,\mathbf{e}_K\}$ using normalized $K$-means clustering (Appendix~\ref{app:codebook_initialization}). Each entry $\mathbf{e}_k\in\mathbb{R}^d$ corresponds to a latent token $c_k$. We obtain the discrete representation of each chunk by assigning it to its nearest codebook entry:
\begin{equation}
    a_s =
    \arg\min_{k\in\{1,\ldots,K\}}
    D(\mathbf{z}_s,\mathbf{e}_k),
    \label{eq:code_assignment}
\end{equation}
where $D$ is the normalized squared distance between layer-normalized representations (\Cref{eq:normalized_distance}). The corresponding discrete token is denoted by $\operatorname{code}(s)=c_{a_s}$.




\paragraph{Hybrid Trajectory Construction}

To teach the LLM to reason with both representations, we construct training trajectories in which individual reasoning spans can be expressed as either text or latent codes. Given the ordered sequence of codes $C_i$ assigned to the chunks of span $S_i$ (\Cref{eq:span_codes}), its representation in a hybrid trajectory is
\begin{equation}
    \widetilde{S}_i =
    \begin{cases}
        S_i, & b_i=0,\\
        \langle\mathrm{rcode}\rangle\,
        C_i\,
        \langle/\mathrm{rcode}\rangle,
        & b_i=1,
    \end{cases}
    \label{eq:span_replacement}
\end{equation}
where $b_i\in\{0,1\}$ indicates whether the span is replaced. We concatenate $(\widetilde{S}_1,\ldots,\widetilde{S}_n)$ in their original order, keeping the question and final answer unchanged.

We construct training trajectories using three modes: \textbf{full-text} ($b_i=0$ for all spans), \textbf{full-code} ($b_i=1$ for all spans), and \textbf{mixed}, where each span is independently replaced according to $b_i\sim\operatorname{Bernoulli}(p(t))$. The first two modes provide supervision on both forms of reasoning, while the mixed mode exposes the model to transitions between representations at different positions. The replacement probability $p(t)$ follows a training-step curriculum (\Cref{eq:replacement_curriculum}), gradually exposing the model to more compressed reasoning contexts.

Since discrete code assignments are obtained before each student forward pass, all supervised positions in the hybrid sequence can be processed in parallel through standard teacher-forced training. The sampling strategy and replacement curriculum are detailed in Appendix~\ref{app:hybrid_construction}.

\paragraph{Joint Training and Functional Alignment}

Learning effective hybrid reasoning requires discrete representations that the LLM can both generate and use as context for subsequent reasoning. To connect representation learning with LLM training, we initialize the latent-token input embeddings and corresponding LM head rows from the codebook. The transition encoder is jointly optimized with the student LLM, which is adapted through low-rank adaptation (LoRA)~\citep{hu2022lora}. The codebook is updated through exponential moving averages (EMA; \Cref{eq:codebook_ema,eq:codebook_update}), with its entries guiding the input-side code embeddings. The output rows are optimized through next-token prediction. A straight-through estimator (STE) allows gradients from the student LLM to reach the transition encoder through the quantized input representations (\Cref{eq:straight_through}).

While next-token supervision trains the model to generate both text and codes, we also want the compressed reasoning context to support subsequent predictions consistent with those obtained from the original textual context. We therefore introduce functional alignment between the frozen teacher conditioned on the full-text trajectory and the student conditioned on the corresponding hybrid trajectory. Although the two contexts differ in length, their textual continuations after compressed regions remain identical, allowing predictions at corresponding positions to be aligned (Appendix~\ref{app:functional_alignment}). Let $\mathcal{J}$ denote these continuation positions, and let $p_0^{(j)}$ and $p_\theta^{(j)}$ denote the teacher and student next-token distributions, respectively, normalized over $\mathcal{V}_{\mathrm{text}}$. We define the functional alignment objective as
\begin{equation}
    \mathcal{L}_{\mathrm{func}}
    =
    \frac{1}{|\mathcal{J}|}
    \sum_{j\in\mathcal{J}}
    D_{\mathrm{KL}}
    \left(
        p_0^{(j)}
        \,\|\,p_\theta^{(j)}
    \right).
    \label{eq:functional_alignment}
\end{equation}

This objective encourages the learned codes to retain information relevant to subsequent reasoning. The complete acquisition objective combines next-token supervision, functional alignment, and codebook regularization:
\begin{equation}
\begin{aligned}
    \mathcal{L}_{\mathrm{ACQ}}
    ={}&
    \mathcal{L}_{\mathrm{SFT}}+\mathcal{L}_{\mathrm{func}}\\
    &+\lambda_{\mathrm{c}}\mathcal{L}_{\mathrm{commit}}
    +\lambda_{\mathrm{u}}\mathcal{L}_{\mathrm{usage}},
\end{aligned}
\label{eq:phase1_objective}
\end{equation}
where $\mathcal{L}_{\mathrm{SFT}}$ provides next-token supervision over the joint vocabulary (\Cref{eq:hybrid_sft}), $\mathcal{L}_{\mathrm{commit}}$ keeps transition representations close to their assigned codebook entries (\Cref{eq:commitment_loss}), and $\mathcal{L}_{\mathrm{usage}}$ encourages broad codebook utilization (\Cref{eq:usage_loss}). The coefficients $\lambda_{\mathrm{c}}$ and $\lambda_{\mathrm{u}}$ control the respective regularization strengths.

After acquisition, the learned code embeddings and output projection rows remain part of the trained student LLM, while the teacher, transition encoder, and code assignment procedure are no longer required for generation.

\subsection{Efficiency-Guided Policy Optimization}
\label{sec:policy_optimization}

Having acquired the ability to reason with both text and latent codes, the model can adjust not only the length of its reasoning but also the representations it uses. We employ RL to optimize the acquired hybrid reasoning policy $\pi_\theta$ for answer correctness and generation efficiency. Since both representations share the same autoregressive generation process, we measure generation cost by the total number of generated tokens, including textual reasoning, latent codes, boundary tokens, and the final answer.

\paragraph{Correctness-Guided Efficiency Reward}

The amount of computation required for reasoning varies across problems. Rather than imposing predefined length targets, we derive a problem-relative length reference from the current policy's successful responses.

For each problem $x$, we sample a group of $G$ responses $\{\mathbf{u}_1,\ldots,\mathbf{u}_G\}$. Let $a_i\in\{0,1\}$ denote answer correctness as determined by a final-answer verifier, $f_i\in\{0,1\}$ denote structural format validity (Appendix~\ref{app:reward_computation}), and $\ell_i=|\mathbf{u}_i|$ denote the generated length of response $i$. We define $\mathcal{G}_x^{+}$ as the set of indices of correct, format-valid, and naturally completed responses. When at least two such responses are available, we compute the reference length as
\begin{equation}
    \widetilde{\ell}_x =
    \operatorname{median}
    \left\{
        \ell_i \mid i\in\mathcal{G}_x^{+}
    \right\}.
    \label{eq:reference_length}
\end{equation}
This reference allows us to evaluate generation cost relative to the model's current ability to solve each problem. We define the efficiency penalty based on the relative excess length of each response:
\begin{equation}
    P_i=
    \begin{cases}
    \displaystyle
    \operatorname{clip}\left(
        \frac{\ell_i-\widetilde{\ell}_x}
        {\widetilde{\ell}_x},0,1
    \right),
    & |\mathcal{G}_x^{+}|\geq 2,\\
    0, & \text{otherwise}.
    \end{cases}
    \label{eq:length_penalty}
\end{equation}

To prioritize answer correctness, we apply the efficiency penalty only to correct responses. Together with a format reward, the resulting objective is
\begin{equation}
    R_i=
    \begin{cases}
        0, & \text{if truncated},\\
        a_i+\lambda_f f_i-\alpha a_iP_i,
        & \text{otherwise}.
    \end{cases}
    \label{eq:efficiency_reward}
\end{equation}
where $\lambda_f$ and $\alpha$ control the strengths of the format reward and efficiency penalty, respectively.

By deriving length references from successful responses, the reward encourages the model to find more economical solutions within its current reasoning capabilities. The efficiency penalty treats textual and latent tokens equally, allowing the model to explore different ways of combining the two representations without explicit rewards for code usage or predefined switching patterns.

\paragraph{Policy Optimization}

We optimize the hybrid reasoning policy using group-relative policy optimization (GRPO)~\citep{shao2024deepseekmath}. We retain groups with resolved correctness outcomes, at least one correct response, and nonzero reward variance (Appendix~\ref{app:group_sampling}). The efficiency reward allows learning to continue even when all responses in a group are correct, as successful trajectories may differ in generation cost. To preserve the relative magnitudes of correctness and efficiency signals, we compute mean-centered advantages without standard deviation normalization (\Cref{eq:group_advantage}). We then update the policy using a clipped surrogate objective with response-level normalization (\Cref{eq:clipped_objective}) and KL regularization against the frozen policy obtained after acquisition (\Cref{eq:phase2_objective}).

Since representation selection is itself part of autoregressive generation, the response-level optimization signal applies to both reasoning content and transitions between textual and latent representations. Efficiency-guided RL thus allows the model to explore not only shorter reasoning trajectories but also more economical ways of representing its reasoning.

\section{Experiments}
\label{sec:experiments}

\begin{table*}[t]
\centering
\begingroup
\footnotesize
\setlength{\tabcolsep}{2pt}
\renewcommand{\arraystretch}{1.12}

\newcommand{\gain}[1]{%
    \textcolor{teal!75!black}{#1\%}%
}

\begin{fullwidthtabular}{34}{l*{4}{cccc}}
\toprule

\rowcolor{gray!20}
\textbf{Method}
& \multicolumn{4}{c}{\textbf{GSM8K}}
& \multicolumn{4}{c}{\textbf{MATH-500}}
& \multicolumn{4}{c}{\textbf{GPQA}}
& \multicolumn{4}{c}{\textbf{MMLU-Pro}} \\

\rowcolor{gray!9}
& \textbf{Acc.} & \textbf{Tok.} & \textbf{RCE} & $\boldsymbol{\Delta}$
& \textbf{Acc.} & \textbf{Tok.} & \textbf{RCE} & $\boldsymbol{\Delta}$
& \textbf{Acc.} & \textbf{Tok.} & \textbf{RCE} & $\boldsymbol{\Delta}$
& \textbf{Acc.} & \textbf{Tok.} & \textbf{RCE} & $\boldsymbol{\Delta}$ \\

\midrule


\rowcolor{gray!12}
\multicolumn{17}{c}{\textbf{Qwen3-1.7B}} \\

Text SFT
& 85.53 & 1,068 & 0.80 & -
& 66.12 & 3,299 & 0.20 & -
& 12.12 & 6,841 & 0.02 & -
& 33.86 & 2,253 & 0.15 & - \\

ACQ
& 77.26 & 757 & \textbf{1.02} & \gain{28}
& 55.85 & 2,352 & \textbf{0.24} & \gain{18}
& 19.70 & 3,238 & \textbf{0.06} & \gain{243}
& 30.29 & 1,022 & \textbf{0.30} & \gain{97} \\

\cmidrule(lr){1-17}

Text + RL
& 87.96 & 714 & 1.23 & -
& 78.47 & 2,586 & 0.30 & -
& 16.16 & 5,882 & 0.03 & -
& 40.86 & 1,841 & 0.22 & - \\

\rowcolor{teal!6}
\textbf{Latent-R1}
& 77.84 & 397 & \textbf{1.96} & \gain{59}
& 62.35 & 1,286 & \textbf{0.48} & \gain{60}
& 22.22 & 1,888 & \textbf{0.12} & \gain{328}
& 36.71 & 714 & \textbf{0.51} & \gain{132} \\

\midrule


\rowcolor{gray!12}
\multicolumn{17}{c}{\textbf{Qwen3-4B}} \\

Text SFT
& 92.77 & 889 & 1.04 & -
& 75.92 & 2,816 & 0.27 & -
& 21.21 & 6,529 & 0.03 & -
& 50.29 & 2,082 & 0.24 & - \\

ACQ
& 87.01 & 775 & \textbf{1.12} & \gain{8}
& 68.33 & 2,380 & \textbf{0.29} & \gain{6}
& 28.79 & 3,115 & \textbf{0.09} & \gain{184}
& 42.57 & 1,145 & \textbf{0.37} & \gain{54} \\

\cmidrule(lr){1-17}

Text + RL
& 94.50 & 671 & 1.41 & -
& 88.42 & 2,296 & 0.39 & -
& 29.80 & 5,825 & 0.05 & -
& 56.29 & 1,685 & 0.33 & - \\

\rowcolor{teal!6}
\textbf{Latent-R1}
& 89.01 & 408 & \textbf{2.18} & \gain{55}
& 75.25 & 1,197 & \textbf{0.63} & \gain{63}
& 29.80 & 1,874 & \textbf{0.16} & \gain{211}
& 49.86 & 707 & \textbf{0.71} & \gain{111} \\

\midrule


\rowcolor{gray!12}
\multicolumn{17}{c}{\textbf{Qwen3-8B}} \\

Text SFT
& 93.68 & 848 & 1.10 & -
& 76.22 & 2,765 & 0.28 & -
& 30.81 & 6,174 & 0.05 & -
& 55.71 & 2,025 & 0.28 & - \\

ACQ
& 90.32 & 731 & \textbf{1.24} & \gain{12}
& 67.60 & 2,264 & \textbf{0.30} & \gain{8}
& 32.83 & 3,427 & \textbf{0.10} & \gain{92}
& 51.86 & 1,179 & \textbf{0.44} & \gain{60} \\

\cmidrule(lr){1-17}

Text + RL
& 95.39 & 722 & 1.32 & -
& 89.90 & 2,387 & 0.38 & -
& 34.85 & 5,646 & 0.06 & -
& 59.00 & 1,841 & 0.32 & - \\

\rowcolor{teal!6}
\textbf{Latent-R1}
& 91.06 & 360 & \textbf{2.53} & \gain{91}
& 75.80 & 1,060 & \textbf{0.72} & \gain{90}
& 38.89 & 1,412 & \textbf{0.28} & \gain{346}
& 55.86 & 617 & \textbf{0.91} & \gain{183} \\

\bottomrule
\end{fullwidthtabular}
\endgroup

\caption{Reasoning performance across four benchmarks and three Qwen3 model scales. Text SFT and ACQ denote the text-only model after SFT and Latent-R1 after discrete code acquisition, respectively. Text + RL and Latent-R1 denote their corresponding models after 200 RL updates. $\Delta$ denotes the relative RCE improvement over the text-only counterpart at the same training stage}
\vspace{-1em}
\label{tab:main_results}
\end{table*}

\subsection{Experimental Setup}
\label{sec:experimental_setup}
\label{sec:benchmark_evaluation}

\paragraph{Training Data}

For discrete code acquisition, we construct a corpus of 719.5k mathematical reasoning trajectories from OpenR1-Math-220k~\citep{openr1math220k}, ODA-Math-460k~\citep{gao2026closing}, and AM-Thinking-v1-Distilled~\citep{tian2025distillation}. The RL training pool comprises 73.7k mathematical problems with verifiable answers, sourced from the acquisition corpus, the GSM8K~\citep{cobbe2021gsm8k} and MATH~\citep{hendrycks2021math} training splits, and DAPO-Math-17k~\citep{yu2025dapo}. Data construction and filtering procedures are detailed in Appendix~\ref{app:training_data}.

\paragraph{Models and Training}

We implement Latent-R1 on Qwen3-\{1.7, 4, 8\}B~\citep{yang2025qwen3}, with a separate transition encoder and codebook for each model scale. During ACQ, we train each model for one epoch with a codebook size of $K=256$, a target chunk length of $m=8$, and regularization coefficients of $\lambda_{\mathrm{c}}=0.5$ and $\lambda_{\mathrm{u}}=0.02$. During RL, we sample $G=8$ responses per problem and collect 64 accepted groups per optimization step, training each model for 200 steps with $\lambda_f=0.1$ and $\alpha=0.2$. Full training configurations are provided in Appendix~\ref{app:training_configuration}.

\paragraph{Baselines}

We train text-only baselines on the same full-text reasoning trajectories (Text SFT), followed by the same efficiency-guided RL procedure (Text + RL). The training datasets, optimization budgets, and principal training configurations are matched across textual and hybrid reasoning models.

\paragraph{Evaluation}

We evaluate mathematical reasoning on GSM8K and MATH-500~\citep{lightman2023verify}. Cross-domain evaluations use GPQA Diamond~\citep{rein2023gpqa} and a stratified subset of 700 questions from MMLU-Pro~\citep{wang2024mmlupro}. All models are evaluated through standard autoregressive decoding with matched sampling settings within each benchmark.

We report response-level accuracy (Acc.), mean generated length (Tok.), and Reasoning Cost-Effectiveness (RCE). We define RCE as the number of correct responses per 1000 generated tokens across the evaluation dataset. Let $N$ denote the number of generated responses, $a_i\in\{0,1\}$ indicate verified answer correctness, and $\ell_i$ denote the total generated length of response $i$:
\begin{equation}
    \mathrm{RCE}
    = 10^3 \frac{\sum_{i=1}^{N}a_i}
                  {\sum_{i=1}^{N}\ell_i}
    = 10^3 \frac{\mathrm{Acc}}{\bar{\ell}},
    \label{eq:apt}
\end{equation}
where $\mathrm{Acc}$ is expressed as a fraction and $\bar{\ell}$ is the mean generated length. Unresolved correctness outcomes are counted as incorrect when computing lower-bound accuracy. Generated tokens include textual reasoning, latent codes, boundary tokens, and the final answer, excluding the input prompt. Further evaluation details are provided in Appendix~\ref{app:evaluation_protocol}.

\subsection{Main Results}
\label{sec:main_results}

As shown in \Cref{tab:main_results}, Latent-R1 achieves higher RCE than its text-only counterparts in all 24 matched comparisons across model scales, benchmarks, and training stages. These gains arise from substantially lower generation costs, with different accuracy-efficiency trade-offs across reasoning tasks.

\paragraph{Mathematical Reasoning}

On GSM8K and MATH-500, Latent-R1 improves RCE by approximately 55\% to 91\% and 60\% to 90\%, respectively, over Text + RL. The reductions in generation cost are proportionally greater than the accompanying reductions in accuracy. At the 8B scale, Latent-R1 generates approximately half as many tokens per response, yielding nearly twice as many correct responses per unit of token expenditure on both benchmarks.

\paragraph{Cross-Domain Reasoning}
\label{sec:generalization_main}

Although trained exclusively on mathematical reasoning data, Latent-R1 exhibits substantial efficiency gains in other reasoning domains. On GPQA, it matches or exceeds the accuracy of Text + RL at all three model scales while reducing generation costs by 68\% to 75\%. It also more than doubles RCE on MMLU-Pro. These results indicate that the acquired reasoning representations are useful beyond the domain in which they are learned.

\paragraph{Effect of Two-Stage Training}

The efficiency advantage of Latent-R1 emerges during discrete code acquisition, with higher RCE than Text SFT across all four benchmarks and three model scales. Efficiency-guided RL subsequently improves accuracy and reduces generation length in every model-benchmark combination. The initial efficiency gains from representation learning are thus further amplified through policy optimization.

\paragraph{Scaling Behavior}

The RCE of Latent-R1 increases with model scale across all four benchmarks, with the 8B model achieving the largest relative gains over text-only reasoning. Notably, the 8B Latent-R1 achieves higher accuracy while generating fewer tokens per response than its 1.7B counterpart on every benchmark, suggesting that greater model capacity can also contribute to more economical reasoning. We further investigate the functionality and utilization of latent representations in \Cref{sec:analysis}.
\section{Analysis}
\label{sec:analysis}

\subsection{Functionality of Latent Codes}
\label{sec:code_functionality}

\begin{figure}[t]
    \centering
    \includegraphics[width=0.9\columnwidth]{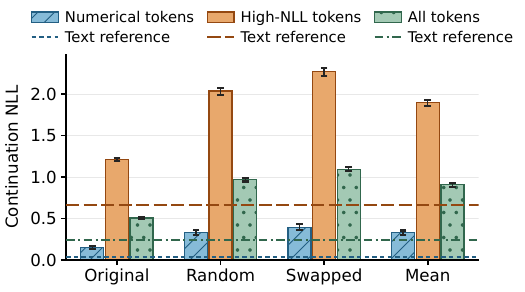}
    \caption{NLL of subsequent reasoning text under different code perturbations using the 4B Latent-R1 before RL. Dashed lines denote the corresponding full-text references, and error bars indicate 95\% bootstrap confidence intervals.}
    \vspace{-1em}
    \label{fig:code_perturbation}
\end{figure}

\begin{figure}[t]
    \centering
    \includegraphics[width=\columnwidth]{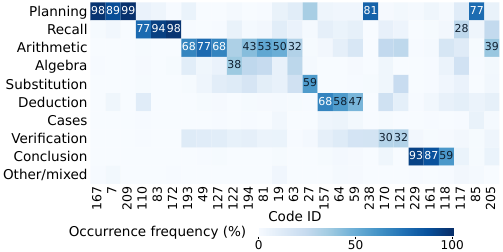}
    \caption{Functional associations of latent codes. Each column shows the distribution of reasoning functions associated with the occurrences of a code.}
    \label{fig:code_functional_alignment}
\end{figure}

\begin{table*}[t]
\centering
\begingroup
\footnotesize
\setlength{\tabcolsep}{2pt}
\renewcommand{\arraystretch}{1.15}

\newcommand{\change}[2]{$#1\to#2$}

\newcolumntype{V}{!{\color{gray!55}\vrule width 0.4pt}}

\begin{fullwidthtabular}{20}{llVccVccVccVcc}
\toprule

\rowcolor{gray!20}
\textbf{Bench.} & \textbf{Scale}
& \multicolumn{2}{cV}{\textbf{Reasoning Text}}
& \multicolumn{2}{cV}{\textbf{Latent Region}}
& \multicolumn{2}{cV}{\textbf{Code Behavior}}
& \multicolumn{2}{c}{\textbf{Vocabulary}} \\

\rowcolor{gray!9}
& &
\textbf{Tokens} & \textbf{Share (\%)} &
\textbf{Tokens} & \textbf{Share (\%)} &
\textbf{Use (\%)} & \textbf{Healthy (\%)} &
\textbf{Active} & $\boldsymbol{K_{\mathrm{eff}}}$ \\

\midrule

GSM. & 1.7B
& \change{433}{57}
& \change{70.2}{20.8}
& \change{134}{132}
& \change{29.8}{79.2}
& \change{69.3}{95.8}
& \change{68.1}{93.9}
& \change{255}{256}
& \change{143.4}{157.1} \\

& 4B
& \change{406}{25}
& \change{71.6}{13.5}
& \change{156}{156}
& \change{28.4}{86.5}
& \change{66.3}{98.6}
& \change{64.3}{97.6}
& \change{254}{254}
& \change{127.7}{141.9} \\

& 8B
& \change{392}{24}
& \change{71.5}{11.8}
& \change{125}{123}
& \change{28.5}{88.2}
& \change{65.2}{98.3}
& \change{63.9}{97.9}
& \change{254}{250}
& \change{144.8}{142.5} \\

\midrule

MATH. & 1.7B
& \change{1347}{100}
& \change{66.2}{12.1}
& \change{551}{557}
& \change{33.8}{87.9}
& \change{70.1}{97.5}
& \change{63.5}{86.1}
& \change{256}{256}
& \change{140.5}{89.5} \\

& 4B
& \change{1246}{32}
& \change{67.7}{7.4}
& \change{564}{474}
& \change{32.3}{92.6}
& \change{71.5}{99.7}
& \change{60.6}{91.2}
& \change{255}{255}
& \change{160.0}{140.7} \\

& 8B
& \change{1120}{26}
& \change{66.9}{7.2}
& \change{561}{365}
& \change{33.1}{92.8}
& \change{69.7}{99.3}
& \change{61.6}{93.1}
& \change{254}{254}
& \change{118.9}{171.5} \\

\bottomrule
\end{fullwidthtabular}
\endgroup

\caption{Hybrid generation behavior before and after efficiency-guided RL. Tokens denotes mean token counts, and Share denotes mean per-response proportions within reasoning regions. Latent regions include code tokens and their boundary markers. Use and Healthy denote code usage and structurally healthy execution, respectively. Active and $K_{\mathrm{eff}}$ denote the number of distinct codes used and the effective vocabulary size, respectively.}
\vspace{-1em}
\label{tab:hybrid_generation}
\end{table*}

\begin{figure}[t]
    \centering
    \includegraphics[width=\columnwidth]{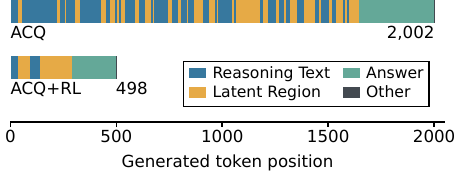}
    \caption{Two correct reasoning trajectories generated by the 4B Latent-R1 before and after RL on the same MATH-500 problem. Colors distinguish token types at their generated positions.}
    \label{fig:hybrid_trajectory_examples}
\end{figure}

The effectiveness of hybrid reasoning depends on whether the acquired codes can carry information relevant to subsequent reasoning. Using the 4B Latent-R1 before RL, we construct hybrid contexts from 2k reasoning trajectories and measure the negative log-likelihood (NLL) of subsequent reasoning text under different code perturbations (Appendix~\ref{app:code_perturbation}). To further understand how reasoning information is organized within the learned vocabulary, we annotate approximately 80k natural reasoning spans from the acquisition corpus using Qwen3.8-27B, independently of their code assignments, and examine the associations between code identities and the reasoning functions of their corresponding spans (Appendix~\ref{app:code_functional_analysis}).

As shown in \Cref{fig:code_perturbation}, the original codes yield consistently lower continuation NLL than their perturbed counterparts, recovering approximately 60\% of the NLL gap between randomly perturbed and full-text contexts for both numerical and high-NLL tokens. The information carried by these codes also exhibits a structured functional distribution across the vocabulary (\Cref{fig:code_functional_alignment}). For instance, over 98\% of the occurrences of $c_{209}$ and $c_{172}$ are associated with planning and recall, respectively. Multiple codes exhibit specialization towards the same reasoning function, while others have broader associations across related functions such as arithmetic and algebraic operations. These findings suggest that discrete code acquisition learns a functionally diverse vocabulary that supports subsequent reasoning, despite the absence of explicit supervision on reasoning functions.

\subsection{Emergence of Efficient Hybrid Reasoning}
\label{sec:hybrid_behavior}

We next investigate how efficiency-guided RL changes the use of the acquired reasoning representations. Across model scales and the two mathematical benchmarks, the mean latent region share increases from 28.4$\sim$33.8\% before RL to 79.2$\sim$92.8\% after RL (\Cref{tab:hybrid_generation}; Appendix~\ref{app:hybrid_diagnostics}). This change is driven primarily by the reduction of textual reasoning, with latent region lengths remaining nearly unchanged on GSM8K and decreasing considerably less than textual reasoning on MATH-500. Rather than uniformly shortening the reasoning trajectory, the model learns to allocate a larger proportion of its computation to more compact representations.

While the overall composition of reasoning trajectories changes substantially, the resulting policy continues to utilize nearly the entire latent vocabulary, and the length distribution of individual latent regions remains relatively stable (Appendix~\ref{app:hybrid_diagnostics}). The ability to switch between representations is also retained. As illustrated in \Cref{fig:hybrid_trajectory_examples}, Latent-R1 produces a substantially shorter reasoning trajectory after RL while still incorporating intermediate textual reasoning between latent regions. Efficiency-guided RL thus changes how the acquired representations are used while preserving the flexibility established during acquisition.

\paragraph{Representation Trade-offs}
\begin{table}[t]
\centering
\begingroup
\footnotesize
\setlength{\tabcolsep}{2pt}
\renewcommand{\arraystretch}{1.0}

\begin{columnwidthtabular}{10}{lcccc}
\toprule

\rowcolor{gray!20}
\textbf{Method}
& \textbf{Acc.}
& \textbf{Tok.}
& \textbf{RCE}
& \textbf{Use (\%)} \\

\midrule

AccFmt
& 86.75 & 2,566 & 0.34 & 22.0 \\

\textbf{Latent-R1}
& 75.25 & 1,197 & \textbf{0.63} & \textbf{99.7} \\

\bottomrule
\end{columnwidthtabular}
\endgroup

\caption{Comparison of reward variants on MATH-500 using the 4B model. AccFmt optimizes correctness and format validity ($\alpha=0$), while Latent-R1 additionally optimizes generation efficiency. Use denotes the percentage of responses containing reasoning codes.}
\label{tab:reward_variants}
\end{table}

To investigate how optimization objectives shape representation selection, we compare Latent-R1 with AccFmt, a variant trained using only answer correctness and format rewards ($\alpha=0$). AccFmt gradually shifts towards textual reasoning, whereas Latent-R1 learns to rely more heavily on compact latent representations and achieves considerably higher RCE (\Cref{tab:reward_variants}). Compared with Text + RL, which optimizes generation efficiency within textual reasoning alone, Latent-R1 achieves substantially greater cost savings at the expense of some accuracy. The availability of both representations therefore introduces an additional dimension for efficiency optimization, allowing the model to adjust not only the amount of reasoning but also how reasoning information is represented.

\subsection{Practical Inference Efficiency}
\label{sec:practical_efficiency}

\begin{figure}[t]
    \centering
    \includegraphics[width=\columnwidth]{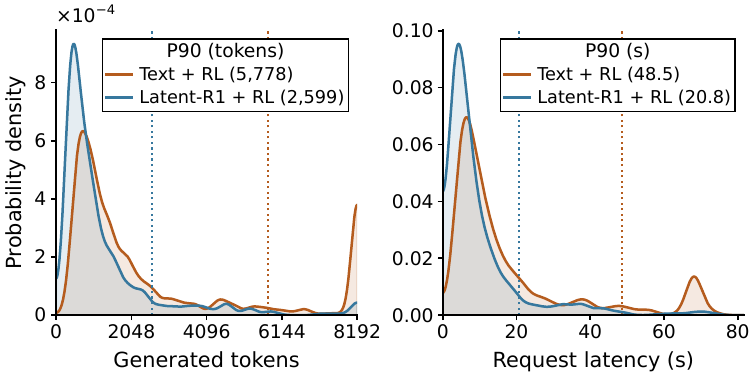}
    \caption{Generation length and request latency distributions of 4B Latent-R1 and Text + RL on MATH-500 under single-request inference. Dotted lines indicate the 90th percentiles.}
    \label{fig:length_latency}
\end{figure}
\begin{table}[t]
\centering
\begingroup
\footnotesize
\setlength{\tabcolsep}{2pt}
\renewcommand{\arraystretch}{1.12}

\newcommand{\gain}[1]{%
    \textcolor{teal!75!black}{+#1}%
}

\begin{columnwidthtabular}{12}{lccccc}
\toprule

\rowcolor{gray!20}
\textbf{Method}
& \textbf{Acc.}
& \textbf{Time (s)}
& \textbf{Tok./s}
& \textbf{Corr./s}
& $\boldsymbol{\Delta}$ \textbf{(\%)} \\

\midrule

\rowcolor{gray!12}
\multicolumn{6}{c}{\textbf{Single-request Inference}} \\

Text + RL
& 89.6
& $18.01_{\pm18.42}$
& 121.5
& 0.050
& - \\

\textbf{Latent-R1}
& 74.4
& $\mathbf{10.09}_{\pm11.23}$
& 122.9
& \textbf{0.074}
& \gain{48} \\

\midrule

\rowcolor{gray!12}
\multicolumn{6}{c}{\textbf{Full-batch Inference}} \\

Text + RL
& 88.0
& 421.43
& 2,609.4
& 1.044
& - \\

\textbf{Latent-R1}
& 75.0
& \textbf{214.91}
& 2,776.8
& \textbf{1.745}
& \gain{67} \\

\bottomrule
\end{columnwidthtabular}
\endgroup

\caption{Inference efficiency of 4B models on MATH-500 using vLLM on a single A100. Time denotes mean request latency with standard deviation or full-batch makespan. Tok./s and Corr./s denote generated tokens and correct responses per second, respectively. $\Delta$ reports the relative improvement in Corr./s.}
\label{tab:inference_efficiency}
\end{table}

To examine how token-based efficiency gains translate into practical inference performance, we compare 4B Latent-R1 and Text + RL on MATH-500 using identical vLLM engine configurations on a single NVIDIA A100 GPU. We consider two inference scenarios: single-request inference, where requests are processed sequentially, and full-batch inference, where all questions are submitted together. Detailed engine configurations and timing protocols are provided in Appendix~\ref{app:inference_protocol}.

The reduction in generation length is accompanied by a corresponding shift in the latency distribution (\Cref{fig:length_latency}). The benefits are particularly pronounced in the upper tail, where Latent-R1 reduces the 90th-percentile request latency from 48.5 to 20.8 seconds. Reducing the number of decoding steps therefore improves responsiveness particularly for requests with long reasoning trajectories.

With comparable token generation throughput, the shorter trajectories produced by Latent-R1 substantially reduce both mean request latency and full-batch makespan (\Cref{tab:inference_efficiency}). Accounting for answer correctness, these reductions yield 48\% and 67\% more correct responses per second in single-request and full-batch inference, respectively. The efficiency gains achieved through representation learning and policy optimization thus translate into actual runtime savings under standard autoregressive execution.

\section{Conclusion}
\label{sec:conclusion}

We introduced Latent-R1, which enables LLMs to freely combine textual and discrete latent reasoning within standard autoregressive generation. Our findings show that LLMs can acquire functionally diverse latent representations and learn to adapt their use to balance reasoning accuracy and generation cost. The resulting efficiency gains extend across model scales and reasoning tasks, translating into practical runtime savings with existing inference frameworks. More broadly, these findings suggest that optimizing inference-time computation involves not only controlling its overall amount but also learning how to allocate it across different reasoning representations.

\section*{Limitations}
\label{sec:limitations}

Although Latent-R1 substantially reduces generation costs, these savings come at the expense of reasoning accuracy on some benchmarks. While this reflects a trade-off between reasoning accuracy and computational cost, further improvements in representation learning and policy optimization are needed to advance the accuracy-efficiency Pareto frontier, enabling both more accurate and more economical reasoning. Due to computational resource constraints, our experiments are limited to three model scales within the Qwen3 family and four reasoning benchmarks. Evaluating Latent-R1 across a broader range of model families and task types would provide a more comprehensive understanding of the generality of the approach and its applicability to different reasoning scenarios.

\bibliography{references}

\appendix
\clearpage
\section*{Appendix}

\section{Related Work}
\label{sec:related_work}

\subsection{Continuous Latent Reasoning}
\label{sec:rw_latent}

Continuous latent reasoning explores whether intermediate computation can be performed directly in the representation space of LLMs. Coconut~\citep{hao2024coconut} feeds the model's last hidden state back as the next input embedding, progressively replacing textual reasoning through curriculum learning. CODI~\citep{shen2025codi} instead transfers reasoning knowledge from explicit CoT through hidden-state self-distillation. Both approaches generate continuous thoughts recurrently, introducing sequential dependencies that limit training parallelism.

Soft Thinking~\citep{zhang2025softthinking} constructs continuous concept tokens from probability-weighted mixtures of token embeddings without additional training. CoLaR~\citep{tan2025colar} compresses consecutive reasoning tokens into continuous embeddings and introduces a probabilistic latent head to enable parallel supervision. Although these approaches offer different mechanisms for efficient reasoning, generating continuous representations requires modifications to conventional decoding, complicating integration with existing inference frameworks.

\subsection{Discrete Latent Reasoning}
\label{sec:rw_discrete}

Discrete latent reasoning represents intermediate computation as vocabulary tokens, offering a more direct connection to standard autoregressive generation. Token Assorted~\citep{su2025tokenassorted} employs a separately trained VQ-VAE to compress textual reasoning chunks. Abstract-CoT~\citep{ramji2026abstractcot} learns abstract tokens through iterative information bottlenecking and self-distillation. CIRF~\citep{lee2026cirf} maps reasoning steps to discrete functional tokens, while DLR~\citep{chang2026dlr} constructs a codebook from visual representations of rendered CoT.

Beyond representation learning, these methods differ in how discrete tokens are used. Token Assorted trains on compressed reasoning prefixes followed by textual continuations. Abstract-CoT restricts intermediate reasoning to abstract tokens through constrained decoding, while CIRF associates functional tokens with optional textual results. These designs impose different assumptions about where latent representations appear or what roles they serve, motivating the joint learning of discrete representations and more flexible reasoning strategies.

\subsection{Hybrid Reasoning}
\label{sec:rw_hybrid}

Hybrid reasoning exploits the varying compression requirements of different reasoning steps. HybridCoT~\citep{shen2025hybridcot} preserves critical textual tokens, such as mathematical operations, while compressing other content into continuous representations. SLT~\citep{xie2026slt} adopts confidence-based selection to determine which reasoning spans can be compressed.

Other studies make representation selection part of policy optimization. HRPO~\citep{yue2025hrpo} learns a gating mechanism that combines sampled token embeddings with previous hidden states. HyRea~\citep{zhao2026hyrea} learns representation switching through supervised initialization followed by RL, while TARPO~\citep{zhang2026tarpo} introduces an action router for token-level representation selection. These approaches enable more adaptive reasoning strategies but require specialized mechanisms to coordinate textual and continuous representations.

\subsection{Efficient Reasoning Optimization}
\label{sec:rw_efficiency}

Efficiency-oriented RL directly optimizes the computational cost of reasoning. L1~\citep{aggarwal2025l1} introduces length-controlled policy optimization to accommodate user-specified token budgets. GRPO-$\lambda$~\citep{dai2025grpolambda} adapts length penalties according to response correctness, accounting for the varying reasoning requirements of different problems. While these approaches primarily optimize reasoning length, hybrid reasoning introduces an additional optimization dimension: the allocation of computation across different representations.

\paragraph{Positioning of Latent-R1}

Latent-R1 brings together discrete representation learning, hybrid reasoning, and efficiency-oriented policy optimization within a unified autoregressive framework. By jointly learning discrete codes and their use in hybrid trajectories, Latent-R1 supports parallel teacher-forced training and flexible representation switching through ordinary token generation. Efficiency-guided RL further optimizes the allocation of reasoning computation between textual and latent representations, extending efficiency optimization beyond trajectory length while retaining compatibility with existing inference frameworks.

\section{Additional Method Details}
\label{app:implementation}

\subsection{Discrete Code Acquisition Details}
\label{app:code_acquisition_details}

\subsubsection{Design Rationale}
\label{app:acq_design_rationale}

\begin{table*}[t]
    \centering
    \begingroup
    \small
    \setlength{\tabcolsep}{4pt}
    \renewcommand{\arraystretch}{1.25}

    \begin{tabular}{
        @{}
        >{\raggedright\arraybackslash}p{0.24\textwidth}
        >{\raggedright\arraybackslash}p{0.22\textwidth}
        >{\raggedright\arraybackslash}p{0.23\textwidth}
        >{\raggedright\arraybackslash}p{0.25\textwidth}
        @{}
    }
        \toprule

        \rowcolor{gray!20}
        \textbf{Acquisition Property}
        & \textbf{Token Assorted}
        & \textbf{Abstract-CoT}
        & \textbf{Latent-R1} \\
        \midrule

        Representation source
        & Text compression
        & Random initialization
        & Pretrained LLM states \\

        Representation supervision
        & Text reconstruction
        & Bottlenecked SFT and self-distillation
        & Functional alignment and joint SFT \\

        Code target adaptation
        & Fixed quantization mapping
        & Iterative sequence regeneration
        & Dynamic quantization \\

        Learning procedure
        & Separate quantizer and LLM training
        & Alternating training stages
        & Joint supervised learning \\

        Autoregressive target generation
        & Not required
        & Required
        & Not required \\

        Attention mechanism
        & Standard causal attention
        & Bottlenecked and causal attention
        & Standard causal attention \\

        Target reasoning structure
        & Compressed prefix
        & Abstract-only reasoning
        & Arbitrary span replacement \\

        \bottomrule
    \end{tabular}

    \endgroup
    \caption{Comparison of discrete latent reasoning acquisition
    approaches in their primary training recipes. The comparison
    focuses on the acquisition of reasoning capabilities before
    subsequent policy optimization.}
    \label{tab:acquisition_paradigm_comparison}
\end{table*}

The acquisition of discrete latent reasoning capabilities involves two closely related learning problems: constructing representations that preserve useful reasoning information and training the LLM to reason with these representations. \Cref{tab:acquisition_paradigm_comparison} compares three approaches to addressing these problems.

Token Assorted~\citep{su2025tokenassorted} learns discrete representations through a separately trained VQ-VAE before incorporating them into LLM training. Although text reconstruction provides a natural objective for learning compressed representations, information useful for reconstructing text may differ from that required for subsequent reasoning. Moreover, the fixed quantization mapping cannot adapt to the reasoning behavior of the LLM during fine-tuning. Our design instead draws on the contextual representations of a pretrained LLM, leveraging its existing reasoning knowledge as the basis for code learning. Joint training and functional alignment further adapt these representations to their utility in subsequent reasoning.

Abstract-CoT~\citep{ramji2026abstractcot} learns abstract reasoning representations directly through LLM post-training. Starting from randomly initialized abstract tokens and sequences, its acquisition process alternates between bottlenecked SFT and on-policy self-distillation, requiring repeated trajectory generation and specialized attention masks. By contrast, Latent-R1 obtains code targets through quantization of pretrained LLM representations. Although these targets evolve during training, they can be determined before each student forward pass. Following encoder and codebook initialization, representation learning and hybrid reasoning acquisition therefore proceed within a unified supervised learning process using standard causal attention and parallel teacher forcing.

These design choices also motivate our span replacement strategy. Rather than prescribing a particular organization of latent and textual reasoning, we expose the model to diverse combinations of the two representations during acquisition. The resulting framework jointly develops the representations and the capability to use them, leaving the optimization of their allocation to the subsequent RL stage.

\subsubsection{Representation Learning and Quantization}
\label{app:span_segmentation}
\label{app:codebook_initialization}
\label{app:codebook_updates}

We identify natural reasoning spans using sentence boundaries, line breaks, and list structures. Within each span, chunk boundaries are selected to maintain approximately balanced token lengths while preserving the integrity of mathematical expressions and other structured content.

The transition encoder $f_\phi$ in \Cref{eq:transition_encoding} consists of a two-layer feed-forward network followed by layer normalization. Before quantization, we initialize the encoder by reconstructing the two components of the transition features. Let $g_\mu$ and $g_\Delta$ denote two linear projections that reconstruct the mean hidden state and terminal residual, respectively. The warmup objective is
\begin{equation}
\begin{aligned}
    \mathcal{L}_{\mathrm{warm}}
    =\frac{1}{|\mathcal{S}_w|d}
    \sum_{s\in\mathcal{S}_w}
    \bigg[
    &\frac{\left\|
        g_\mu(\mathbf{z}_s)-\bar{\mathbf{h}}_s
    \right\|_2^2}{\sigma_\mu^2}\\
    +&\frac{\left\|
        g_\Delta(\mathbf{z}_s)-\Delta\mathbf{h}_s
    \right\|_2^2}{\sigma_\Delta^2}
    \bigg],
\end{aligned}
\label{eq:encoder_warmup}
\end{equation}
where $\mathcal{S}_w$ denotes the warmup chunks, and $\sigma_\mu$ and $\sigma_\Delta$ are the root-mean-square scales of the two feature components. Normalizing the reconstruction errors balances the contributions of both features to the learned representation.

After warmup, the reconstruction projections are discarded, and we initialize the codebook by applying normalized $K$-means clustering to the encoded representations. Both clustering and subsequent code assignment use the normalized squared distance
\begin{equation}
    D(\mathbf{z},\mathbf{e})
    =
    \frac{1}{d}
    \left\|
        \operatorname{LN}(\mathbf{z})
        -\operatorname{LN}(\mathbf{e})
    \right\|_2^2,
    \label{eq:normalized_distance}
\end{equation}
where $\operatorname{LN}$ denotes layer normalization over the feature dimension.

As the transition encoder evolves during training, the codebook follows the distribution of the learned representations through EMA updates. At training step $t$, let $n_k^{(t)}$ denote the number of chunks assigned to code $k$. We maintain the assignment count $N_k^{(t)}$ and representation sum $\mathbf{M}_k^{(t)}$ as
\begin{equation}
\begin{aligned}
    N_k^{(t)}
    &=
    \rho N_k^{(t-1)}
    +(1-\rho)n_k^{(t)},\\
    \mathbf{M}_k^{(t)}
    &=
    \rho\mathbf{M}_k^{(t-1)}
    +(1-\rho)
    \sum_{s:a_s=k}\mathbf{z}_s,
\end{aligned}
\label{eq:codebook_ema}
\end{equation}
where $\rho$ controls the rate of adaptation. The updated codebook entry is
\begin{equation}
    \mathbf{e}_k^{(t)}
    =
    \frac{\mathbf{M}_k^{(t)}}
         {\widetilde{N}_k^{(t)}},
    \label{eq:codebook_update}
\end{equation}
with $\widetilde{N}_k^{(t)}$ denoting the smoothed assignment count.

\subsubsection{Hybrid Trajectory Construction}
\label{app:hybrid_construction}

For each reasoning span $S_i$, its latent representation preserves the original order of its constituent chunks:
\begin{equation}
    C_i =
    \left(
        \operatorname{code}(s_{i,1}),
        \ldots,
        \operatorname{code}(s_{i,q_i})
    \right).
    \label{eq:span_codes}
\end{equation}

Following the span replacement scheme in \Cref{eq:span_replacement}, we sample the full-text, full-code, and mixed modes with probabilities $0.15$, $0.15$, and $0.70$, respectively. In the mixed mode, each span is independently selected for replacement:
\begin{equation}
    b_i\sim\operatorname{Bernoulli}(p(t)).
    \label{eq:replacement_sampling}
\end{equation}

To gradually increase the reliance on latent representations during acquisition, we schedule the replacement probability as
\begin{equation}
    p(t)=
    0.1+0.5\min\left(
        1,\frac{t}{0.6T}
    \right),
    \label{eq:replacement_curriculum}
\end{equation}
where $T$ denotes the total number of training steps. This curriculum initially provides richer textual contexts and progressively increases the degree of reasoning compression. Code assignments are recomputed as the transition encoder and codebook evolve throughout training.

\subsubsection{Joint Training Objectives}
\label{app:joint_training}

\paragraph{Straight-Through Estimation}

To jointly optimize the transition encoder and the student LLM, we express the quantized input representation of a chunk $s$ as
\begin{equation}
    \widetilde{\mathbf{e}}_s
    =
    \mathbf{z}_s+
    \operatorname{sg}
    \left(
        \mathbf{e}_{a_s}-\mathbf{z}_s
    \right),
    \label{eq:straight_through}
\end{equation}
where $\operatorname{sg}(\cdot)$ denotes the stop-gradient operator. The forward pass uses the assigned codebook vector, while the backward pass allows the transition encoder to receive supervision from the LLM.

\paragraph{Supervised Learning}

Let $\mathbf{u}=(u_1,\ldots,u_M)$ denote a constructed hybrid sequence. We define $\mathcal{T}$ and $\mathcal{P}$ as the sets of supervised text and boundary positions, and latent code positions, respectively. Excluding prompt positions, the supervised objective is
\begin{equation}
\begin{aligned}
    \mathcal{L}_{\mathrm{SFT}}
    =-\frac{1}{|\mathcal{T}|+|\mathcal{P}|}
    \sum_{j\in\mathcal{T}\cup\mathcal{P}}
    \log p_\theta(u_j\mid u_{<j}).
\end{aligned}
\label{eq:hybrid_sft}
\end{equation}
Both textual and latent tokens are therefore learned under the same autoregressive likelihood objective.

\paragraph{Commitment Loss}

Let $\mathcal{Q}$ denote the source chunks corresponding to the supervised code positions in $\mathcal{P}$. To maintain consistency between the encoded representations and their discrete assignments, we introduce the commitment loss
\begin{equation}
    \mathcal{L}_{\mathrm{commit}}
    =
    \frac{1}{4|\mathcal{Q}|d}
    \sum_{s\in\mathcal{Q}}
    \left\|
        \mathbf{z}_s-
        \operatorname{sg}(\mathbf{e}_{a_s})
    \right\|_2^2.
    \label{eq:commitment_loss}
\end{equation}
While EMA updates move the codebook towards the encoded representations, the commitment loss encourages the representations to remain close to their assigned entries.

\paragraph{Code Usage Regularization}

To encourage the use of diverse discrete representations, we define a soft assignment distribution over the codebook:
\begin{equation}
    q_{s,k}=
    \frac{
        \exp[-D(\mathbf{z}_s,\mathbf{e}_k)/\tau_u]
    }{
        \sum_{k'=1}^{K}
        \exp[-D(\mathbf{z}_s,\mathbf{e}_{k'})/\tau_u]
    },
    \label{eq:soft_code_assignment}
\end{equation}
where $\tau_u$ denotes the temperature. Averaging over the corresponding chunks yields
\begin{equation}
    \bar{q}_k=
    \frac{1}{|\mathcal{Q}|}
    \sum_{s\in\mathcal{Q}}q_{s,k}.
    \label{eq:code_usage_distribution}
\end{equation}

The usage loss encourages balanced utilization by minimizing the divergence between the aggregate assignment distribution and a uniform distribution $\mathcal{U}_K$:
\begin{equation}
    \mathcal{L}_{\mathrm{usage}}
    =
    D_{\mathrm{KL}}
    \left(
        \bar{\mathbf{q}}
        \,\|\,\mathcal{U}_K
    \right)
    =
    \sum_{k=1}^{K}
    \bar{q}_k\log(K\bar{q}_k).
    \label{eq:usage_loss}
\end{equation}
Regularizing the aggregate distribution rather than individual assignments encourages vocabulary diversity while allowing each chunk to retain a distinct representation.

\paragraph{Functional Alignment}
\label{app:functional_alignment}

To construct the alignment positions $\mathcal{J}$ in \Cref{eq:functional_alignment}, we sample contiguous runs of compressed spans with probability $0.3$ and collect up to 32 subsequent text tokens, stopping at the next compressed region. For runs ending the reasoning phase, the continuation may extend to the final answer. The selected tokens are aligned with their corresponding positions in the original full-text sequence.

\subsection{Efficiency-Guided Policy Optimization Details}
\label{app:policy_optimization_details}

\subsubsection{Reward Computation}
\label{app:reward_computation}

The format reward in \Cref{eq:efficiency_reward} maintains the structural validity of hybrid reasoning trajectories. A valid response closes the thinking region exactly once, with all latent regions properly delimited and non-nested within the thinking region. Latent codes must appear inside latent regions, while ordinary text must appear outside them. These conditions impose no requirements on the amount or position of latent reasoning.

To establish the problem-relative reference length, we identify successful responses within each sampled group:
\begin{equation}
    \mathcal{G}_x^{+}
    =
    \left\{
        i \mid
        a_i=1,\;
        f_i=1,\;
        \mathrm{stop}(\mathbf{u}_i)=1
    \right\},
    \label{eq:clean_responses}
\end{equation}
where $\mathrm{stop}(\mathbf{u}_i)=1$ indicates that the response terminates normally. Responses that exhaust the generation budget without termination receive zero reward.

To preserve answer correctness as the primary optimization signal, we choose reward coefficients satisfying $\alpha+\lambda_f<1$. This ensures that a correctly answered and normally completed response receives a higher reward than an incorrect one, regardless of their generation lengths or format validity.

\subsubsection{Policy Optimization}
\label{app:group_sampling}
\label{app:policy_objective}

Following the group selection criteria in \Cref{sec:policy_optimization}, we retain response groups with resolved correctness outcomes, at least one correct response, and nonzero reward variance. For each retained group, we compute the response-level advantage as
\begin{equation}
    \widehat{A}_i
    =
    R_i-\frac{1}{G}
    \sum_{j=1}^{G}R_j.
    \label{eq:group_advantage}
\end{equation}
By omitting standard deviation normalization, we preserve the magnitude of reward differences, allowing relatively small efficiency preferences to coexist with stronger correctness signals.

Let $\pi_{\mathrm{old}}$ denote the policy used to generate the current batch. For token $u_{i,t}$ in response $\mathbf{u}_i$, we define the likelihood ratio
\begin{equation}
    r_{i,t}(\theta)
    =
    \frac{
        \pi_\theta(u_{i,t}\mid x,\mathbf{u}_{i,<t})
    }{
        \pi_{\mathrm{old}}(u_{i,t}\mid x,\mathbf{u}_{i,<t})
    },
    \label{eq:policy_ratio}
\end{equation}
and its clipped counterpart
\begin{equation}
    \bar{r}_{i,t}(\theta)
    =
    \operatorname{clip}
    \left(
        r_{i,t}(\theta),
        1-\epsilon,1+\epsilon
    \right),
    \label{eq:clipped_ratio}
\end{equation}
where $\epsilon$ is the clipping threshold. The clipped policy optimization objective is
\begin{equation}
\begin{aligned}
    \mathcal{L}_{\mathrm{clip}}
    =
    -\frac{1}{G}
    \sum_{i=1}^{G}
    \frac{1}{\ell_i}
    \sum_{t=1}^{\ell_i}
    \min\Big(
    &r_{i,t}(\theta)\widehat{A}_i,\\
    &\bar{r}_{i,t}(\theta)\widehat{A}_i
    \Big).
\end{aligned}
\label{eq:clipped_objective}
\end{equation}
Averaging token-level losses within each response gives trajectories equal aggregation weights, preventing longer trajectories from receiving greater weight solely because they contain more tokens.

We further regularize the policy against the frozen reference policy $\pi_{\mathrm{ref}}$ obtained after acquisition. The complete optimization objective is
\begin{equation}
    \mathcal{L}_{\mathrm{RL}}
    =
    \mathcal{L}_{\mathrm{clip}}
    +\beta\mathcal{L}_{\mathrm{KL}},
    \label{eq:phase2_objective}
\end{equation}
where $\mathcal{L}_{\mathrm{KL}}$ is a low-variance sampled estimate of the KL divergence between the current and reference policies, and $\beta$ controls the regularization strength.

\section{Additional Experimental Details}
\label{app:experimental_details}

\subsection{Training Data}
\label{app:training_data}

\subsubsection{Acquisition Data}
\label{app:acquisition_data}

For discrete code acquisition, we construct a mathematical reasoning corpus from OpenR1-Math-220k~\citep{openr1math220k}, ODA-Math-460k~\citep{gao2026closing}, and AM-Thinking-v1-Distilled~\citep{tian2025distillation}. Each training example consists of a problem, a full-text reasoning trajectory, and a final answer. We normalize the reasoning and answer segments according to the Qwen3 chat template, retaining trajectories with fewer than 4,000 reasoning tokens and 1,000 answer tokens.

The resulting corpus contains 719,524 reasoning trajectories covering 649,249 unique problems. Both Latent-R1 and its text-only counterparts are trained on the same source trajectories during the acquisition stage.

\subsubsection{RL Data}
\label{app:rl_data}

For policy optimization, we construct a pool of mathematical problems from the acquisition corpus, the training splits of GSM8K~\citep{cobbe2021gsm8k} and MATH~\citep{hendrycks2021math}, and DAPO-Math-17k~\citep{yu2025dapo}. We normalize and deduplicate the questions and retain problems with verifiable reference answers, yielding 73,776 training problems.

Unlike the acquisition corpus, the RL dataset contains only questions and reference answers. The model generates its own reasoning trajectories and receives feedback based on answer correctness, format validity, and generation efficiency.

\subsection{Training Configuration}
\label{app:training_configuration}

We apply the same two-stage training recipe across the three Qwen3 model scales. The general training configurations and acquisition-specific hyperparameters are summarized in \Cref{tab:training_configuration,tab:acquisition_configuration}.

\begin{table}[t]
    \centering
    \small
    \setlength{\tabcolsep}{3.5pt}
    \renewcommand{\arraystretch}{1.12}
    \begin{tabular}{
        @{}
        >{\raggedright\arraybackslash}p{0.42\columnwidth}
        cc
        @{}
    }
        \toprule
        \rowcolor{gray!20}
        \textbf{Hyperparameter}
        & \textbf{ACQ}
        & \textbf{RL} \\
        \midrule

        Optimizer steps
        & 89,941 & 200 \\
        LoRA rank
        & 16 & 128 \\
        LoRA $\alpha_{\mathrm{LoRA}}$
        & 32 & 256 \\
        Learning rate
        & $2\times10^{-4}$ & $2\times10^{-6}$ \\
        LR warmup steps
        & 1,000 & - \\
        Global batch size
        & 8 & 512 \\

        \midrule
        \rowcolor{gray!10}
        \multicolumn{3}{l}{\textbf{Policy Optimization}} \\

        Group size $G$
        & - & 8 \\
        Groups per update
        & - & 64 \\
        Epochs per batch
        & - & 1 \\
        Format coefficient $\lambda_f$
        & - & 0.1 \\
        Efficiency coefficient $\alpha$
        & - & 0.2 \\
        KL coefficient $\beta$
        & - & 0.001 \\
        Clipping threshold $\epsilon$
        & - & 0.2 \\

        \midrule
        \rowcolor{gray!10}
        \multicolumn{3}{l}{\textbf{Rollout Generation}} \\

        Temperature
        & - & 0.7 \\
        Top-$p$
        & - & 0.95 \\
        Maximum generated tokens
        & - & 8,192 \\
        Repetition penalty
        & - & 1.0 \\

        \bottomrule
    \end{tabular}
    \caption{Training configurations for discrete code acquisition
    and efficiency-guided RL. Batch sizes count training trajectories
    for ACQ and accepted responses for RL.}
    \label{tab:training_configuration}
\end{table}
\begin{table}[t]
    \centering
    \small
    \setlength{\tabcolsep}{4pt}
    \renewcommand{\arraystretch}{1.12}
    \begin{tabular}{@{}>{\raggedright\arraybackslash}p{0.67\columnwidth}c@{}}
        \toprule
        \rowcolor{gray!20}
        \textbf{Hyperparameter} & \textbf{Value} \\
        \midrule

        \rowcolor{gray!10}
        \multicolumn{2}{l}{\textbf{Discrete Representation}} \\
        Codebook size $K$ & 256 \\
        Target chunk length $m$ & 8 \\
        Encoder depth & 2 \\
        EMA decay $\rho$ & 0.995 \\

        \midrule
        \rowcolor{gray!10}
        \multicolumn{2}{l}{\textbf{Hybrid Trajectory Construction}} \\
        Full-text probability & 0.15 \\
        Full-code probability & 0.15 \\
        Mixed probability & 0.70 \\
        Initial replacement probability & 0.1 \\
        Final replacement probability & 0.6 \\
        Replacement curriculum duration & 60\% \\

        \midrule
        \rowcolor{gray!10}
        \multicolumn{2}{l}{\textbf{Joint Training Objectives}} \\
        Commitment coefficient $\lambda_{\mathrm{c}}$ & 0.5 \\
        Usage coefficient $\lambda_{\mathrm{u}}$ & 0.02 \\
        Functional alignment coefficient & 1.0 \\
        Alignment region sampling probability & 0.3 \\
        Maximum continuation window & 32 \\

        \bottomrule
    \end{tabular}
    \caption{Hyperparameters specific to discrete code acquisition.
    The continuation window is measured in text tokens.}
    \label{tab:acquisition_configuration}
\end{table}

\subsubsection{Discrete Code Acquisition}
\label{app:acquisition_configuration}

We initialize a separate transition encoder and codebook for each model scale following the procedure described in Appendix~\ref{app:codebook_initialization}. The pretrained LLM is adapted using LoRA, while the transition encoder and codebook evolve through joint training under the acquisition objective in \Cref{eq:phase1_objective}.

We train each model for one epoch over the acquisition corpus using AdamW with a linear learning rate decay following warmup. The replacement curriculum in \Cref{eq:replacement_curriculum} progressively increases the exposure to compressed reasoning contexts. The resulting checkpoint is used for both evaluation and subsequent policy optimization.

\subsubsection{Efficiency-Guided RL}
\label{app:rl_configuration}

We initialize the RL policy by merging the LoRA weights obtained during acquisition into the backbone while retaining the learned latent vocabulary and its representations. A new LoRA adapter is then trained using the efficiency-guided policy optimization procedure described in \Cref{sec:policy_optimization}.

Each optimization batch comprises 64 accepted response groups, corresponding to 512 generated responses. We perform one policy optimization epoch per batch and retain the checkpoint after 200 optimizer steps for the main experiments.

\subsubsection{Text-Only Baselines}
\label{app:baseline_configuration}

Text SFT is initialized from the same pretrained Qwen3 checkpoints and trained on the original full-text reasoning trajectories without vocabulary expansion or span replacement. The backbone adaptation and optimization configurations follow those used during discrete code acquisition.

Text + RL subsequently applies the efficiency-guided RL procedure to the corresponding Text SFT checkpoint, using the same training pool, reward coefficients, and optimization budget as Latent-R1. The format validity check is adapted to textual reasoning sequences.

\subsection{Evaluation Protocol}
\label{app:evaluation_protocol}

\subsubsection{Benchmarks and Generation Settings}
\label{app:evaluation_benchmarks}

We evaluate mathematical reasoning on GSM8K and MATH-500, covering 1,319 grade-school mathematical problems and 500 problems involving more advanced mathematical concepts, respectively. To examine reasoning beyond the training domain, we use the 198 questions in GPQA Diamond and a stratified subset of 700 questions from MMLU-Pro, covering scientific reasoning and broader knowledge-based tasks.

All models are evaluated using standard autoregressive generation with vLLM. We use a temperature of $0.7$ and top-$p$ sampling with $p=0.95$, without additional repetition penalties. The maximum generation length is 8,192 tokens for GSM8K, MATH-500, and GPQA, and 4,096 tokens for MMLU-Pro. Latent-R1 freely generates textual and latent tokens without constraints on their allocation within the reasoning trajectory.

Evaluation metrics are aggregated at the response level under matched sampling configurations within each benchmark. The benchmark-specific sampling configurations are documented in the evaluation code.

\subsubsection{Answer Verification}
\label{app:answer_verification}

For mathematical reasoning tasks, we extract the final answer from each generated response and determine correctness through mathematical equivalence checking. For GPQA and MMLU-Pro, we extract the predicted option label from the final answer and compare it with the reference label.

Responses without a verifiable correct answer are counted as incorrect. Generation costs are computed over all evaluated responses, including unsuccessful ones, following the definition of RCE in \Cref{eq:apt}.

\section{Additional Analyses}
\subsection{Functionality of Latent Codes}

\paragraph{Code Perturbation}
\label{app:code_perturbation}

We conduct the code perturbation analysis using the 4B Latent-R1 before RL on 2,000 reasoning trajectories sampled from the acquisition corpus. For each trajectory, we construct a hybrid context containing a target segment of consecutive compressed reasoning spans. We perturb the codes within this segment while retaining the remaining context and the original textual continuation. We evaluate up to 32 reasoning text tokens following the target segment, stopping at the next latent region or the end of the reasoning phase.

We consider four conditions:
\begin{compactitem}
    \item \textbf{Original}: retain the original codebook vectors assigned to the compressed spans.
    \item \textbf{Random}: independently replace each vector with a uniformly sampled vector from the remaining codebook entries.
    \item \textbf{Swapped}: replace the target code sequence with codes from another trajectory, matching the sequence length through truncation or repetition when necessary.
    \item \textbf{Mean}: replace each vector with the mean of all 256 codebook vectors.
\end{compactitem}

The full-text reference is obtained by evaluating the same continuation tokens conditioned on the original textual context using the same model. We compute token-level NLL across five bins of target segment lengths and separately examine numerical tokens containing digits and high-NLL tokens belonging to the upper third of the full-text NLL distribution. The two subsets contain 7,385 and 14,607 tokens, respectively, and may overlap. We estimate 95\% confidence intervals through 2,000 bootstrap resamples at the source trajectory level, preserving paired predictions across conditions.

To quantify the contribution of the acquired codes to continuation prediction, we measure the proportion of the NLL gap between randomly perturbed and full-text contexts recovered by the original codes:
\begin{equation}
    \mathrm{Recovery} =
    \frac{
        \mathrm{NLL}_{\mathrm{Random}}
        -\mathrm{NLL}_{\mathrm{Original}}
    }{
        \mathrm{NLL}_{\mathrm{Random}}
        -\mathrm{NLL}_{\mathrm{Text}}
    }.
    \label{eq:nll_gap_recovery}
\end{equation}
The resulting recovery rates are 60.1\% and 60.0\% for numerical and high-NLL tokens, respectively.

\paragraph{Functional Associations}
\label{app:code_functional_analysis}

The discrete code acquisition process establishes a correspondence between natural reasoning spans and their latent code sequences, allowing us to investigate the functional organization of the acquired vocabulary through its association with the original reasoning text. Using the 4B Latent-R1 before RL, we obtain code assignments for approximately 80k natural reasoning spans sampled from the acquisition corpus.

We define ten reasoning function categories, covering operations such as planning, recall, arithmetic, algebraic transformation, and deduction. We use Qwen3.8-27B to identify the dominant reasoning function of each span, providing its original text and up to 48 preceding tokens as context. The annotations are performed independently of the corresponding code identities.

Each code occurrence is then associated with the reasoning function assigned to its containing span. By aggregating these associations across spans, we obtain the empirical distribution of reasoning functions associated with each code:
\begin{equation}
    P(f\mid c_k)
    =
    \frac{n_{k,f}}
         {\sum_{f'\in\mathcal{F}}n_{k,f'}},
    \label{eq:code_functional_association}
\end{equation}
where $n_{k,f}$ denotes the number of occurrences of code $c_k$ in spans labeled with function $f$, and $\mathcal{F}$ denotes the set of reasoning function categories. This distribution characterizes how strongly each code is associated with different types of reasoning operations.

To visualize representative functional associations within the vocabulary, we select 27 codes based on their functional distributions on a discovery split and their frequencies in generated reasoning trajectories. The selected codes and their ordering are fixed before confirmation. The distributions presented in \Cref{fig:code_functional_alignment} are computed on a separate confirmation split containing disjoint problems.

\subsection{Hybrid Reasoning Behavior}
\label{app:hybrid_diagnostics}

\paragraph{Behavioral Metrics}

We analyze the generated responses of Latent-R1 before and after RL across all three model scales on GSM8K and MATH-500. All responses are included in the aggregate statistics, regardless of answer correctness or structural validity.

For response $i$, let $T_i$, $C_i$, and $B_i$ denote the numbers of reasoning text tokens, latent codes, and latent region boundary tokens, respectively. The latent region share is computed as the mean proportion of reasoning tokens allocated to latent regions:
\begin{equation}
    \rho_{\mathrm{latent}}
    =
    \frac{1}{N}\sum_{i=1}^{N}
    \frac{C_i+B_i}{T_i+C_i+B_i}.
    \label{eq:latent_region_share}
\end{equation}
The reasoning text share is defined analogously using $T_i$.

Code usage measures the proportion of responses containing at least one latent code. Healthy execution measures the proportion of responses containing valid, nonempty latent regions, terminating normally below the generation limit with exactly one closing reasoning marker, and containing no malformed structures or runs of 100 or more identical consecutive codes.

To characterize vocabulary utilization, we measure both the number of distinct codes appearing in generated reasoning trajectories and the effective vocabulary size. Given the empirical frequency distribution $p_k$ over generated code tokens, the latter is defined as
\begin{equation}
    K_{\mathrm{eff}}
    =
    \exp\left(
        -\sum_{k:p_k>0}p_k\log p_k
    \right).
    \label{eq:effective_vocab}
\end{equation}
While the active vocabulary size measures the breadth of code usage, the effective vocabulary size additionally accounts for the distribution of usage across individual codes.

\paragraph{Latent Vocabulary Utilization}

\begin{figure*}[t]
    \centering
    \includegraphics[width=\textwidth]{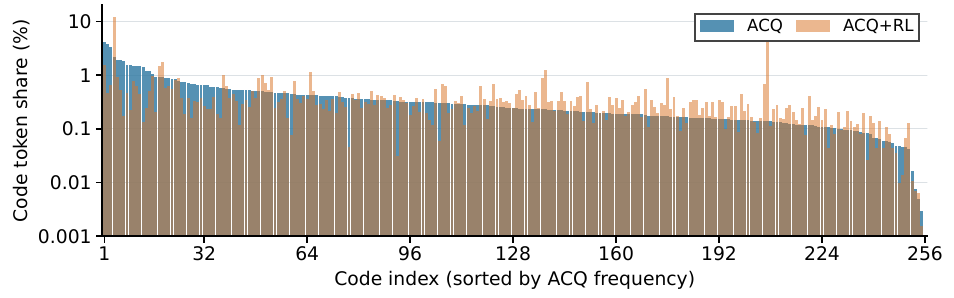}
    \caption{Latent code utilization of the 4B Latent-R1 before and after RL on MATH-500. Codes are ordered by their generation frequencies before RL, with the corresponding frequencies after RL overlaid at the same positions. The vertical axis shows the percentage of each code among all generated code tokens on a logarithmic scale.}
    \label{fig:latent_code_frequency}
\end{figure*}

To examine how RL affects the utilization of individual latent codes, we compare their generation frequencies before and after policy optimization. As shown in \Cref{fig:latent_code_frequency}, RL substantially reshapes the frequency distribution established during acquisition. Several previously infrequent codes become more prominent, while the relative frequencies of some initially dominant codes decrease. Although the number of active codes remains unchanged at 255, the effective vocabulary size decreases from 160.0 to 140.7, indicating a more concentrated distribution of code usage. These observations suggest that efficiency-guided RL develops distinct preferences over the acquired reasoning vocabulary.

\paragraph{Local Region Organization}

\begin{figure}[t]
    \centering
    \includegraphics[width=\columnwidth]{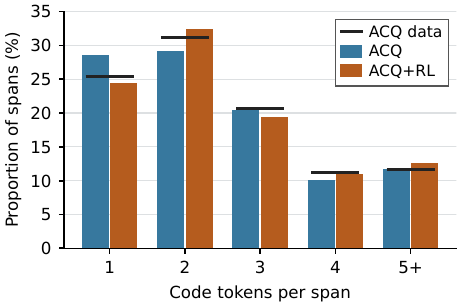}
    \caption{Distributions of code sequence lengths in acquisition training spans and generated latent regions of the 4B Latent-R1 before and after RL on MATH-500. Lengths count latent codes without boundary tokens.}
    \label{fig:latent_region_lengths_full}
\end{figure}

We further examine how latent codes are organized within individual reasoning regions. We measure the number of codes in each complete, nonempty latent region containing only latent codes, excluding the boundary tokens. \Cref{fig:latent_region_lengths_full} compares the resulting distributions with the lengths of code sequences representing natural reasoning spans during acquisition.

Regions containing two to four codes account for 62.9\% of the acquisition spans, 59.7\% of the regions generated before RL, and 62.9\% of those generated after RL. The median generated region length is two codes both before and after RL. The model thus predominantly organizes its latent reasoning into short code sequences, exhibiting a local representation granularity similar to that established during acquisition.

\subsection{Continued Policy Optimization}
\label{sec:effect_efficiency_rl}

\begin{figure}[t]
    \centering
    \includegraphics[width=\columnwidth]{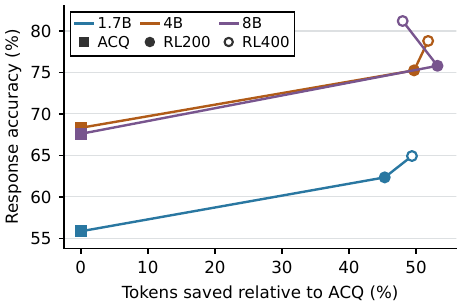}
    \caption{Accuracy and generation cost trade-offs on MATH-500 across three model scales during policy optimization. Token savings are measured relative to each model's acquisition checkpoint. Connected points represent checkpoints before RL and after 200 and 400 RL updates.}
    \label{fig:efficiency_trajectories_full}
\end{figure}

To investigate how the accuracy-efficiency trade-off evolves during policy optimization, we continue training Latent-R1 across all three model scales to 400 RL updates. \Cref{fig:efficiency_trajectories_full} presents the optimization trajectories on MATH-500, measuring reasoning accuracy and token savings relative to each model's acquisition checkpoint.

The first 200 RL updates improve reasoning accuracy while reducing generation costs substantially across all three model scales. Continued optimization further improves accuracy, with different changes in generation cost. The 1.7B and 4B models achieve additional token savings, while the 8B model allocates more tokens to reasoning, improving its accuracy from 75.8\% to 81.2\% while maintaining 48.0\% token savings relative to acquisition.

These results illustrate how continued policy optimization can further improve reasoning accuracy while maintaining substantial efficiency gains, allowing hybrid reasoning policies to explore different accuracy-efficiency trade-offs throughout training.

\subsection{Inference Benchmark Protocol}
\label{app:inference_protocol}

\begin{table}[t]
    \centering
    \begingroup
    \footnotesize
    \setlength{\tabcolsep}{3pt}
    \renewcommand{\arraystretch}{1.12}

    \begin{columnwidthtabular}{4}{lc}
        \toprule
        \rowcolor{gray!20}
        \textbf{Configuration} & \textbf{Setting} \\
        \midrule
        GPU                      & A100-SXM4-80GB \\
        Inference engine         & vLLM 0.11.0 \\
        Model precision          & BF16 \\
        Tensor parallelism       & 1 \\
        Maximum model length     & 16,384 \\
        Maximum concurrent sequences & 256 \\
        Maximum batched tokens   & 16,384 \\
        GPU memory utilization   & 0.90 \\
        Prefix caching           & Enabled \\
        Chunked prefill           & Enabled \\
        Temperature              & 0.7 \\
        Top-$p$                  & 0.95 \\
        Maximum generation length & 8,192 \\
        \bottomrule
    \end{columnwidthtabular}
    \endgroup

    \caption{Inference configuration for the practical efficiency evaluation on MATH-500.}
    \label{tab:inference_configuration}
\end{table}

We evaluate the 4B Text + RL and Latent-R1 models as standalone checkpoints using identical inference configurations (\Cref{tab:inference_configuration}). Each evaluation generates one response per question across all 500 MATH-500 problems. We perform an untimed warmup and reset the prefix cache before each evaluation. All timing measurements cover the generation calls, excluding model loading, warmup, offline tokenization, output serialization, and answer verification. The reported latency standard deviation is computed across individual requests in single-request inference.

\section{Illustrative Hybrid Reasoning Trace}
\label{app:hybrid_example}

\begin{table*}[ht]
    \centering
    \begingroup
    \small
    \setlength{\tabcolsep}{6pt}
    \renewcommand{\arraystretch}{1.25}

    \newcommand{\latentregion}[1]{%
        \textcolor{teal!75!black}{\ensuremath{[#1]}}%
    }

    \begin{tabular}{@{}p{0.13\textwidth}p{0.83\textwidth}@{}}
        \toprule

        \rowcolor{gray!20}
        \multicolumn{2}{c}{\textbf{Example from Latent-R1 (1.7B)}} \\
        \midrule

        \textbf{Question}
        &
        Chatty prepared three dozen eggs for her four children's
        Easter activity. Assuming each child gets the same number
        of eggs, how many eggs does each child receive?
        \\

        \midrule

        \textbf{Reasoning}
        &
        Okay, let's see. The problem is about Chatty preparing eggs
        for her four children's Easter activity.
        \latentregion{168}
        \latentregion{207,111}
        \latentregion{113,59}
        \latentregion{14,50,62}

        Let me calculate that: 3 times 12 is 36.
        \latentregion{248,229}
        \latentregion{137,168}
        \latentregion{66,9,228}
        \latentregion{223,53}
        \latentregion{57}

        4 times 9 is 36, right?
        \latentregion{32,234}
        \latentregion{125}
        \latentregion{159}
        \latentregion{96,109,62}
        \latentregion{57}
        \latentregion{216,143}
        \latentregion{112}
        \latentregion{115}
        \\

        \midrule

        \textbf{Answer}
        &
        Each child receives $\boxed{9}$ eggs.
        \\

        \bottomrule
    \end{tabular}

    \endgroup
    \caption{An actual hybrid reasoning trajectory generated by
    Latent-R1. Colored brackets denote individual latent regions,
    with numbers indicating the original code IDs in generation
    order. Text and code sequences are preserved, with latent-region
    delimiters represented by brackets and sequence-level special
    tokens omitted for readability.}
    \label{tab:hybrid_trace}
\end{table*}

\Cref{tab:hybrid_trace} presents a reasoning trajectory generated by
the 1.7B Latent-R1 on GSM8K. The model alternates between textual
reasoning and latent regions before producing its final answer.

\end{document}